\pdfoutput=1
\documentclass[journal]{IEEEtran}
\usepackage[T1]{fontenc}
\usepackage[utf8]{inputenc}
\usepackage{amsmath,amssymb,graphicx,booktabs,array}
\usepackage{makecell,tabularx}
\usepackage{algorithm,algorithmic}
\usepackage{cite}
\usepackage[hidelinks,pdfusetitle]{hyperref}
\hypersetup{pdflang={en-US}}
\usepackage{stfloats}
\usepackage{placeins}

\newcommand{\tablefont}{\fontsize{8pt}{9.5pt}\selectfont}
\newcolumntype{L}{>{\raggedright\arraybackslash}X}
\newcolumntype{R}{>{\raggedleft\arraybackslash}X}
\title{Self-Supervised Network-Guided Physical Candidate Inference for Reduced-Band LWIR Material Identification and Texture Recovery}

\author{Xiaolin~Huang, Lilian~Zhang, Zhihe~Chen, Shuo~Liu, Yangfan~Xu, Xiaofeng~He, Wenqi~Wu, and~Chen~Fan%
\thanks{This work was supported by the National Natural Science Foundation of China under Grants 62103429 and 62673486, and the Innovation Research Foundation of National University of Defense Technology (No. 24-ZZCX-JDZ-28).}%
\thanks{Xiaolin Huang and Lilian Zhang contributed equally to this work.}%
\thanks{All authors are with the College of Intelligence Science and Technology, National University of Defense Technology, Changsha 410073, China.}%
\thanks{Corresponding author: Chen Fan (e-mail: fanchen@nudt.edu.cn).}}

\begin{document}
\maketitle

\begin{abstract}
Long-wave infrared (LWIR) hyperspectral radiance decomposition supports joint material identification, temperature estimation, and thermal-illumination texture recovery. Under reduced spectral bands, adjustments to temperature and the thermal lighting factor can partly compensate for emissivity differences, allowing distinct material--parameter combinations to produce nearly indistinguishable radiance fits. To resolve this physical-equivalence ambiguity, we propose Self-Supervised Network-Guided Physical Candidate Inference (SS-NPCI). Specifically, self-supervised initialization networks predict per-pixel temperature search centers and spatial material probabilities from physical radiance cues without ground-truth component labels. Anchored by these predictions, joint physical candidates bind each material to its grid-selected temperature and closed-form estimate of the thermal lighting factor, and residual-gated sequential multi-scale spatial scoring disambiguates competing candidates within a fixed retained pool. Finally, exploiting smoother intra-material temperature variation, a spatially smoothed auxiliary temperature guides closed-form re-estimation of the thermal lighting factor under the selected material emissivity without altering the selected labels or temperatures. At 49 bands on a real LWIR observation, fixed-pool spatial disambiguation raises conditional selection accuracy on retained-reference pixels from 57.20\% to 89.67\%, with 88.07\% overall accuracy. Across six band configurations from 49 down to 4 bands, SS-NPCI achieves the highest average material accuracy and interior texture recovery (Edge F1 and SSIM) in every configuration, maintains sub-0.21~K temperature MAE, and runs one to two orders of magnitude faster than physical optimization.
\end{abstract}


\section{Introduction}
Long-wave infrared (LWIR) hyperspectral imaging records wavelength-dependent thermal radiance emitted and reflected by scene surfaces, providing physical cues for estimating surface temperature, material emissivity, and environmental thermal illumination~\cite{manolakis2019lwir}. Building on this physical coupling, Bao \emph{et~al.} introduced heat-assisted detection and ranging (HADAR)~\cite{bao2023hadar}, which overcomes the ghosting effect of conventional thermal imaging by unifying temperature, material emissivity, and environmental thermal-illumination texture in a single radiance formulation and recovering them jointly via temperature--emissivity--texture (TeX) decomposition. Under this model, we investigate joint material identification and interior thermal-illumination texture recovery from reduced-band LWIR observations containing 49 or fewer spectral channels.

Reducing the observed spectral bands weakens both spectral discriminability across materials and observational constraints on temperature and environmental illumination. Crucially, the primary bottleneck is not that the forward radiance model fails to fit the measurements, but that adjustments to temperature and the thermal lighting factor can partly compensate for emissivity differences, creating \emph{physical-equivalence ambiguity}: distinct combinations of material, temperature, and thermal lighting factor yield nearly identical radiance residuals on the retained bands while implying different material identities and spatial illumination structures. As our controlled diagnostics demonstrate on real 49-band observations with a 30-class material library, pixelwise physical search retains the reference material among the top-10 candidates for 98.21\% of pixels, yet selecting the candidate with the smallest radiance residual identifies the correct material on only 57.20\% of those pixels.

Resolving such ambiguity requires coupling physical fitting with cross-pixel spatial evidence while keeping each candidate's material identity bound to its physically consistent temperature and thermal lighting factor. Moreover, training an initializer for downstream physical search entails a different objective from direct end-to-end classification: local search requires high-coverage temperature centers and discriminative spatial material probabilities rather than high standalone classification accuracy. In our 49-band comparison, the direct output of the mixed-supervision TeX-Net baseline achieves higher standalone overall accuracy (OA) than our self-supervised initializer (77.68\% vs. 55.21\%), yet the OA ranking reverses after the shared physical search and spatial selection procedure (73.74\% vs. 88.07\%). Finally, within a homogeneous material region, surface temperature varies more smoothly than reflected environmental illumination, whereas pixelwise radiance fitting tends to absorb high-frequency illumination texture into local temperature fluctuations. Exploiting this spatial-scale separation enables a smoothed auxiliary temperature field to suppress temperature-induced texture absorption and guide closed-form re-estimation of the thermal lighting factor under the spatially selected material emissivity.

Based on these insights, we propose Self-Supervised Network-Guided Physical Candidate Inference (SS-NPCI). Its main contributions are threefold:
\begin{enumerate}
\item \textbf{Search-Oriented Self-Supervised Initialization:} We formulate self-supervised initialization specifically for downstream physical candidate inference. Pixel-dependent temperature output windows derived from observed brightness-temperature statistics anchor local temperature search, while radiance reconstruction with amplitude and spectral-derivative terms, library matching of inverted emissivity prototypes, cross-band temperature consistency, and staged branch updates jointly learn search centers and informative spatial material probabilities without ground-truth component labels.
\item \textbf{Joint Physical Candidate Construction and Multi-Scale Spatial Disambiguation:} To resolve physical-equivalence ambiguity under band reduction, we build joint candidates binding each library material to its grid-selected temperature and closed-form estimate of the thermal lighting factor. Within a fixed retained pool, sequential multi-scale spatial scoring aggregates residual-gated local, nonlocal, and regional material evidence while preserving pixelwise material--parameter coupling.
\item \textbf{Auxiliary-Temperature-Guided Thermal Lighting Factor Re-estimation:} To recover interior thermal-illumination texture while suppressing texture absorption by pixelwise temperature fluctuations, we construct a spatially smoothed auxiliary temperature from retained candidates and re-estimate the thermal lighting factor in closed form from the original observations with the spatially selected material emissivity held fixed, preserving the selected material labels and candidate temperatures.
\end{enumerate}

We evaluate SS-NPCI in controlled spectral-budget degradation tests across six band configurations---49, 36, 25, 16, 9, and 4 bands---on the real HADAR Scene11 observation with dense references, comparing against physical optimization via TeX-SGD~\cite{bao2023hadar}, learned decomposition via TeX-Net~\cite{bao2023hadar}, and the supervised spatial--spectral classifier MambaHSI~\cite{li2024mambahsi}, complemented by qualitative visual inspection on real scenes from the IH Dataset~\cite{yellin2024ih}. Across the six spectral budgets on Scene11, SS-NPCI ranks first among all four methods in average accuracy (AA) across every configuration and in OA in four, reaching 88.07\% at 49 bands; among the three joint decomposition methods, it achieves the highest interior Edge F1 and SSIM across all six configurations and the lowest temperature mean absolute error (MAE) in five, while running one to two orders of magnitude faster than TeX-SGD.

The remainder of this paper is organized as follows. Section~\ref{sec:related} reviews related work. Section~\ref{sec:problem} formulates the forward model and reduced-band inference requirements. Section~\ref{sec:method} presents the SS-NPCI framework in detail. Section~\ref{sec:experiments} reports full-system comparisons, mechanism ablations, and qualitative results, and Section~\ref{sec:conclusion} concludes the paper.

\section{Related Work}\label{sec:related}
\subsection{Thermal-Infrared Decomposition and Material Identification}
Temperature--emissivity separation (TES) in thermal infrared remote sensing introduces spectral constraints to resolve the underdetermined coupling between surface temperature and emissivity. Classical formulations span empirical band-ratio and minimum--maximum difference relations for multispectral data~\cite{gillespie1998tes}, piecewise linear emissivity constraints for hyperspectral imagery~\cite{wang2011lse}, dictionary-based sparse emissivity representations (DSRE)~\cite{ma2023dsre}, and Bayesian copula-chain priors that capture interband emissivity dependence and uncertainty~\cite{ash2024copula}. More recently, Tempelman \emph{et~al.}~\cite{tempelman2025probabilistic} developed physics-guided variational inference to estimate per-pixel emissivity distributions conditioned on scene-level atmospheric and background estimates for material matching. Whereas their method performs per-pixel distributional inference, our framework aggregates cross-pixel spatial evidence across discrete joint physical candidates to disambiguate competing library materials under band reduction.

Extending classical TES to passive scene perception, HADAR~\cite{bao2023hadar} embeds environmental thermal illumination into the radiance model to jointly recover temperature, emissivity, and geometric texture via physical optimization (TeX-SGD) or learned prediction (TeX-Net). Subsequent studies have broadened thermal decomposition models and benchmarks: Bao \emph{et~al.}~\cite{bao2024blurry} analyzed spectral sampling and ghosting in broadband thermal imagery, demonstrating four-band texture recovery in simulation; Han \emph{et~al.}~\cite{han2025ptg} introduced phasor-based thermography for passive material discrimination and texture extraction; the SLOT solver in TAG~\cite{xu2026tag} employs a library-free continuous B-spline emissivity representation to accommodate intra-material variation; and TeX-1500~\cite{dai2026tex1500} provides paired real-world LWIR continuous-field benchmarks. Distinct from library-free continuous-emissivity solvers, we address reduced-band decomposition under a known material library and two environmental endmembers, focusing on disambiguating competing discrete material hypotheses and recovering interior illumination texture.

\subsection{Learning-Assisted Inversion and Spatial--Spectral Modeling}
Combining physical forward models with learned priors has proven effective across hyperspectral inverse problems, including model-based iterative unfolding~\cite{xie2022mhf}, learned spectral-prior unmixing~\cite{deng2024diffusion}, minimum-simplex-constrained hyperspectral unmixing~\cite{rasti2022misicnet}, and zero-shot hyperspectral sharpening~\cite{dian2023zeroshot}. In parallel, spatial--spectral deep networks have advanced hyperspectral classification, progressing from transformer-based spectral sequence modeling in SpectralFormer~\cite{hong2022spectralformer} to whole-image state-space modeling in MambaHSI~\cite{li2024mambahsi}. In LWIR classification, TERN-CRF~\cite{cao2022terncrf} uses a residual network to extract and fuse spectral and local spatial features, followed by a temperature-guided conditional random field to refine the classification map, while graph-cut Potts models~\cite{boykov2001graphcuts} and total-variation unmixing~\cite{iordache2012tv} encourage spatial consistency on discrete labels or continuous abundances.

However, purely data-driven classifiers do not recover temperature or illumination texture; majority-label smoothing acts solely on output label maps without revisiting physical fits, and standard pairwise Potts smoothing penalizes only local adjacent-label disagreements. Our framework bridges these paradigms by pairing physics-guided self-supervised initialization with multi-scale local, nonlocal, and regional spatial disambiguation directly inside a fixed pool of joint physical candidates.

\section{Problem Formulation}\label{sec:problem}
\subsection{Forward Radiance Model and Recovery Objectives}\label{sec:recovery-goal}
Let $x\in\Omega$ denote a spatial pixel and $\Lambda_K=\{\lambda_1,\ldots,\lambda_K\}$ the ordered set of $K$ retained wavelengths ($\lambda_1<\cdots<\lambda_K$). Given a material library of $C$ classes with dimensionless emissivity spectra $\epsilon_m(\lambda)$ ($m\in\{1,\ldots,C\}$) and two environmental spectral-radiance endmembers $S_1(\lambda), S_2(\lambda)$, the incident environmental radiance at pixel $x$ is modeled as~\cite{bao2023hadar}
\begin{equation}
E_x(\lambda;v(x))=v(x)S_1(\lambda)+[1-v(x)]S_2(\lambda),
\label{eq:environment-radiance}
\end{equation}
where $v(x)\in[0,1]$ is the thermal lighting factor (the mixing weight of $S_1$), forming the spatial field $V$. The noise-free LWIR forward radiance model is
\begin{equation}
\hat S_x(\lambda;m,T,v)=\epsilon_m(\lambda)B(\lambda,T)+[1-\epsilon_m(\lambda)]E_x(\lambda;v),
\label{eq:forward-model}
\end{equation}
where $B(\lambda,T)$ is the Planck blackbody spectral radiance at temperature $T$ (in K). Both observations $\mathbf S_x=[S_x(\lambda_1),\ldots,S_x(\lambda_K)]^{\mathsf T}$ and endmembers are expressed in wavelength-domain radiance units ($\mathrm{W\,m^{-2}\,sr^{-1}\,\mu m^{-1}}$). Given $\mathbf S_x$, $\{\epsilon_m\}_{m=1}^{C}$, and $(S_1,S_2)$ restricted to $\Lambda_K$, our goal is to estimate the discrete material field $M$, temperature field $T$, and thermal lighting factor field $V$, whose spatial variation within material regions captures environmental thermal-illumination texture.

\subsection{Reduced-Band Ambiguity and Inference Requirements}
In~\eqref{eq:forward-model}, the emitted and reflected contributions to the modeled radiance are $\epsilon_m(\lambda)B(\lambda,T)$ and $[1-\epsilon_m(\lambda)]E_x(\lambda;v)$, respectively. As $K$ decreases, discriminative emissivity features at omitted wavelengths are lost, and variations in $(T,v)$ can partially offset differences between $\epsilon_m$ and $\epsilon_{m'}$. Consequently, multiple tuples $(m,T_m,v_m)$ achieve nearly identical radiance fits on $\Lambda_K$ while producing different material assignments and thermal lighting factor fields.

This coupling imposes three requirements on reduced-band inference: (i) initialization must supply high-coverage local temperature search centers and informative spatial material probabilities to guide downstream physical search; (ii) spatial disambiguation must compare \emph{joint} physical candidates $(m,T_m,v_m,R_m)$ so that selecting a material preserves its physically linked parameters; and (iii) interior texture recovery must decouple high-frequency illumination structure in $V$ from low-frequency temperature variation within each material region.

\section{Method}\label{sec:method}
\subsection{Framework Overview}
\begin{figure*}[!t]
\centering
\includegraphics[width=0.95\textwidth]{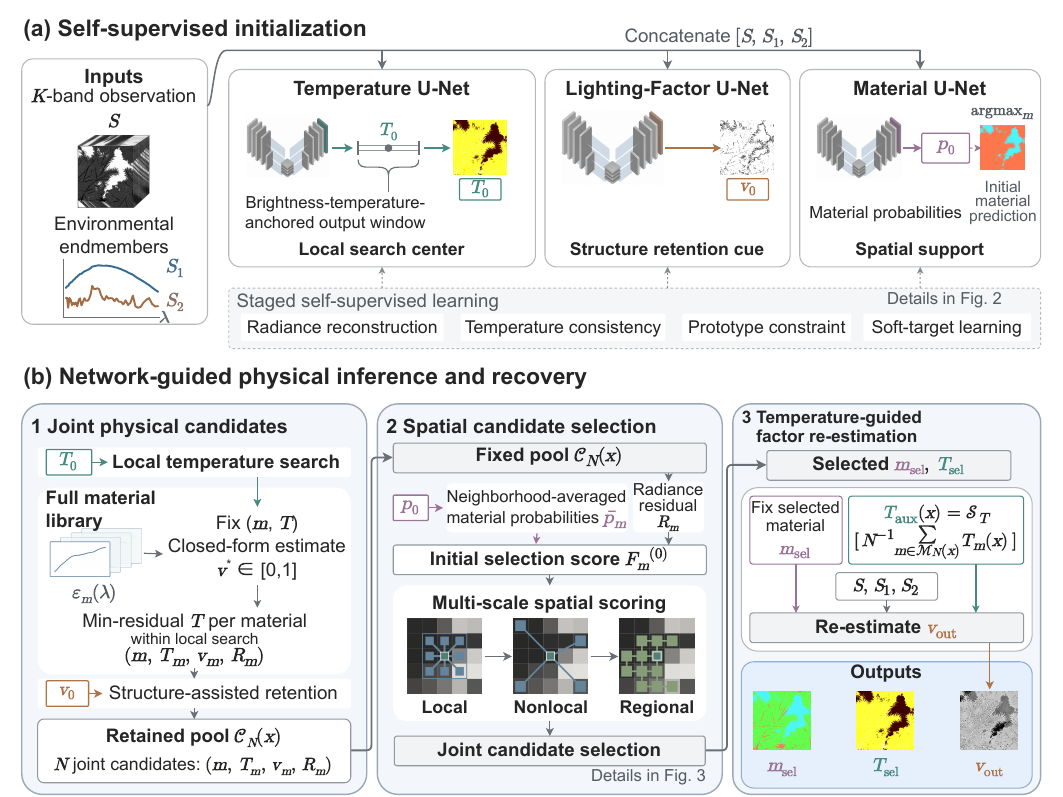}
\caption{Overview of Self-Supervised Network-Guided Physical Candidate Inference (SS-NPCI). (a) Self-supervised U-Nets (frozen at inference) predict initial temperature $T_0$, thermal lighting factor $v_0$, and material probabilities $p_0$. (b) Local physical search constructs joint candidates $(m,T_m,v_m,R_m)$ over the material library; within the fixed retained pool, residual-gated initial, local, nonlocal, and regional evidence sequentially updates candidate scores before selecting the lowest-scoring candidate $(m_{\rm sel},T_{\rm sel},v_{\rm sel})$. Spatial smoothing of candidate temperatures yields $T_{\rm aux}$ for closed-form factor re-estimation under fixed $m_{\rm sel}$, returning $(m_{\rm sel},T_{\rm sel},v_{\rm out})$.}\label{fig:placeholder-framework}
\end{figure*}

Fig.~\ref{fig:placeholder-framework} and Algorithm~\ref{alg:ss-npci} summarize the complete SS-NPCI pipeline. During offline training on simulated observations, three unshared U-Nets learn self-supervised initialization $(p_0,T_0,v_0)$ via radiance reconstruction with amplitude and spectral-derivative terms, library-matching prototypes, cross-band temperature consistency, and staged branch updates. At inference, network weights remain frozen: $T_0$ centers a local temperature grid search over all $C$ library materials with closed-form estimation of $v_m$, retaining the top-$N$ joint candidates per pixel. Residual-gated local, nonlocal, and regional evidence then sequentially updates candidate scores within the fixed pool to select $(m_{\rm sel},T_{\rm sel},v_{\rm sel})$, after which a spatially smoothed auxiliary temperature $T_{\rm aux}$ guides closed-form re-estimation of $v_{\rm out}$ with $m_{\rm sel}$ held fixed.

\begin{algorithm}[!t]
\caption{Inference Procedure of SS-NPCI}
\label{alg:ss-npci}
\begin{algorithmic}[1]
\REQUIRE Observations $\mathbf S$, library $\{\epsilon_m\}_{m=1}^C$, endmembers $(S_1,S_2)$ on $\Lambda_K$, frozen initialization networks.
\ENSURE Material $m_{\rm sel}$, temperature $T_{\rm sel}$, emissivity $\epsilon_{m_{\rm sel}}$, thermal lighting factor $v_{\rm out}$.
\STATE \textbf{Initialization:} Forward pass on $[S, S_1, S_2]$ to obtain $(p_0, T_0, v_0)$ via~\eqref{eq:temperature-window}--\eqref{eq:material-interface}.
\STATE \textbf{Joint Candidate Construction:} For each pixel $x$ and material $m\in\{1,\ldots,C\}$, evaluate local temperature grid $\mathcal T_x = [T_0(x)-1\text{ K}, T_0(x)+1\text{ K}]$ (step $0.05\text{ K}$): compute closed-form $v^*(m,T,x)$ via~\eqref{eq:analytic-v}, pick $T_m(x)=\arg\min_{T\in\mathcal T_x} R_x(m,T)$, and store $c_m(x)=(m,T_m,v_m,R_m)$.
\STATE \textbf{Candidate Retention:} Retain top-$N$ ($N=10$) candidates per pixel using $R'_m(x)$ in~\eqref{eq:prefilter-score} to form fixed pool $\mathcal C_N(x)$.
\STATE \textbf{Multi-Scale Spatial Disambiguation:} Within $\mathcal C_N(x)$, compute residual-gated initial penalty $L_m$~\eqref{eq:initial-support-penalty} and adaptive score $F_m^{(0)}$~\eqref{eq:spatial-candidate-score}; sequentially add the local ($L_m^{\rm loc}$) and nonlocal ($L_m^{\rm nl}$) support penalties, then subtract the gated regional coherence reward ($\eta_m Q_{r(x),m}$) to obtain $F_m(x)$.
\STATE \textbf{Joint Selection:} Set $m_{\rm sel}(x)=\arg\min_{m\in\mathcal M_N(x)} F_m(x)$ and retrieve linked $T_{\rm sel}(x)=T_{m_{\rm sel}}(x)$.
\STATE \textbf{Auxiliary-Temperature-Guided Factor Re-estimation:} Compute $T_{\rm aux}=\mathcal S_T(\bar T_{\rm pool})$ using a $3\times 3$ mean filter~\eqref{eq:auxiliary-temperature}, and solve $v_{\rm out}(x)=v^*(m_{\rm sel}(x), T_{\rm aux}(x), x)$ via~\eqref{eq:analytic-v}.
\end{algorithmic}
\end{algorithm}

\subsection{Search-Oriented Self-Supervised Initialization Learning}\label{sec:initialization}
\begin{figure*}[!t]
\centering
\includegraphics[width=\textwidth]{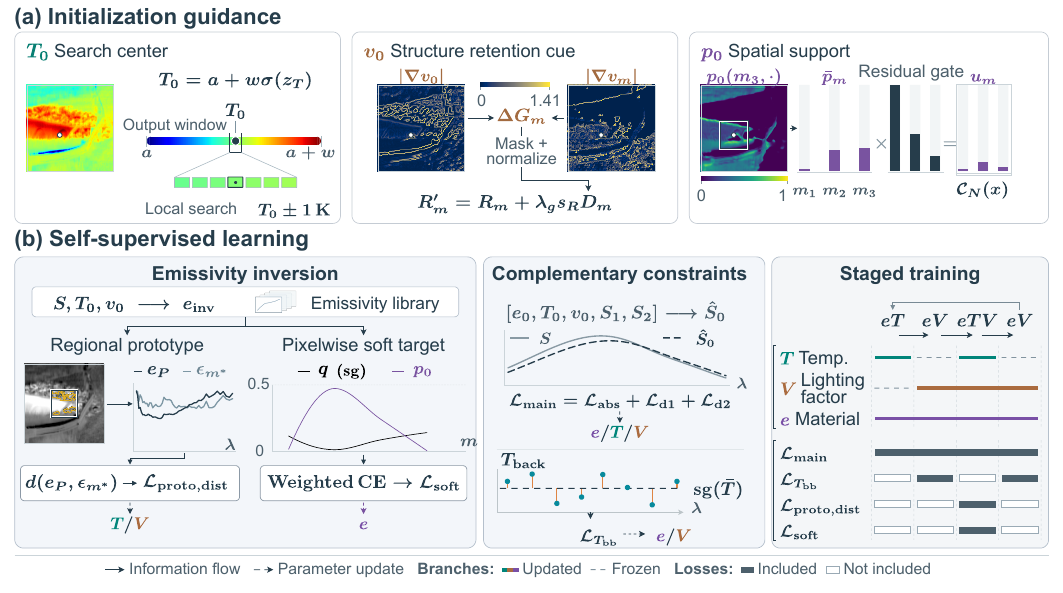}
\caption{Search-oriented self-supervised initialization. (a) Roles of $(T_0, v_0, p_0)$ in downstream candidate search, retention, and spatial support. (b) Self-supervised objectives combining radiance reconstruction with amplitude and spectral-derivative terms, regional inverted-emissivity prototypes, pixelwise soft targets, and cross-band temperature consistency under the staged update cycle $eT\to eV\to eTV\to eV$ (sg denotes stop-gradient).}\label{fig:initialization-mechanism}
\end{figure*}

To provide per-pixel temperature search centers and informative spatial material probabilities without ground-truth supervision, we broadcast $S_1, S_2$ spatially, concatenate them with observation $S$ along the channel dimension (forming a $3K\times H\times W$ tensor in physical radiance units), and feed the resulting tensor to three unshared U-Nets~\cite{ronneberger2015unet} that output material logits $\boldsymbol z\in\mathbb R^C$, temperature scalar $z_T$, and factor scalar $z_v$. A separate model is trained per band configuration. Fig.~\ref{fig:initialization-mechanism} illustrates the initialization learning mechanism and staged schedule.

\subsubsection{Brightness-Temperature-Anchored Output Parameterization}
Because downstream search explores only a narrow $\pm 1\text{ K}$ interval around $T_0(x)$, a fixed global temperature range yields poor initial coverage. We therefore invert observed radiance at each retained band via the inverse Planck function to obtain brightness temperatures $T_b(\lambda,x)=B^{-1}(\lambda,S_x(\lambda))$ and anchor a pixel-adaptive window around their 95th percentile $t_b(x)=\operatorname{Perc}_{95}\{T_b(\lambda,x):\lambda\in\Lambda_K\}$:
\begin{equation}
\begin{aligned}
a(x)&=\operatorname{clip}(t_b(x)-\delta_b, T_{\min}, T_{\max}),\\
b(x)&=\operatorname{clip}(t_b(x)+\delta_b, T_{\min}, T_{\max}),\\
T_0(x)&=a(x)+\max\{b(x)-a(x), w_{\min}\}\,\sigma(z_T(x)),\\
v_0(x)&=\sigma(z_v(x)),
\end{aligned}\label{eq:temperature-window}
\end{equation}
where $\sigma$ is the sigmoid function, $\delta_b=15\text{ K}$, $[T_{\min},T_{\max}]=[250,370]\text{ K}$, and $w_{\min}=10\text{ K}$.

For the material branch, two softmax temperatures separate forward-model reconstruction ($\tau_e=0.5$) from cross-entropy supervision and inference support ($\tau_p=1.0$):
\begin{equation}
\begin{aligned}
p^{(\tau)}(m,x)&=\operatorname{softmax}_m(\boldsymbol z(x)/\tau),\\
e_0(\lambda,x)&=\sum_{m=1}^{C}p^{(\tau_e)}(m,x)\epsilon_m(\lambda),\\
p_0(m,x)&=p^{(\tau_p)}(m,x).
\end{aligned}\label{eq:material-interface}
\end{equation}

\subsubsection{Physics-Guided Self-Supervised Objectives}
Substituting $(e_0,T_0,v_0)$ into~\eqref{eq:forward-model} yields reconstructed radiance $\hat S_0(\lambda,x)$ and residual $\Delta S_x(\lambda)=\hat S_0(\lambda,x)-S_x(\lambda)$. To constrain both radiance magnitude and spectral shape on the non-uniform wavelength grid $\Lambda_K$, the main reconstruction loss combines amplitude and first- and second-order finite-difference wavelength derivatives integrated over $[\lambda_1,\lambda_K]$:
\begin{equation}
\begin{aligned}
\mathcal L_{\rm main} &= \underbrace{\left\langle\int_{\Lambda_K}|\Delta S_x|\,\mathrm d\lambda\right\rangle_x}_{\mathcal L_{\rm abs}}
+ \underbrace{\left\langle\int_{\Lambda_K}|\partial_\lambda\Delta S_x|\,\mathrm d\lambda\right\rangle_x}_{\mathcal L_{\rm d1}}\\
&\quad + \underbrace{\left\langle\int_{\Lambda_K}|\partial_\lambda^2\Delta S_x|\,\mathrm d\lambda\right\rangle_x}_{\mathcal L_{\rm d2}},
\end{aligned}
\label{eq:main-reconstruction}
\end{equation}
where $\langle\cdot\rangle_x$ denotes batch-pixel averaging.

Because radiance reconstruction alone suffers from component compensation, we add three complementary physical constraints:

\emph{1) Library Matching via Inverted Emissivity (Soft Targets and Regional Prototypes):} Given current $(T_0,v_0)$ and $E_0(\lambda,x)=E_x(\lambda;v_0(x))$, inverting~\eqref{eq:forward-model} yields the bounded inverted emissivity
\begin{equation}
e_{\rm inv}(\lambda,x)=\operatorname{clip}_{[0.02,0.98]}\!\left(\frac{S_x(\lambda)-E_0(\lambda,x)}{B(\lambda,T_0(x))-E_0(\lambda,x)}\right).
\label{eq:emissivity-inversion}
\end{equation}
We compute its integrated $L_1$ spectral distance $d_m(x)=\int_{\Lambda_K}|e_{\rm inv}(\lambda,x)-\epsilon_m(\lambda)|\,\mathrm d\lambda$ to each library entry and form detached soft targets $q_m(x)=\operatorname{sg}[\operatorname{softmax}_m(-d_m(x)/\tau_s)]$. These supervise the material branch via stability-weighted cross-entropy:
\begin{equation}
\mathcal L_{\rm soft}
=-\frac{\sum_x a_{\rm inv}(x)\sum_{m=1}^{C}q_m(x)\log p_0(m,x)}{\sum_x a_{\rm inv}(x)},
\label{eq:soft-target-loss}
\end{equation}
where $a_{\rm inv}(x)\in[0,1]$ downweights pixels with small inversion denominators. Simultaneously, to constrain $(T_0,v_0)$ against the library without noisy pixelwise gradients, we average $e_{\rm inv}$ over the dominant predicted-class pixels $\Omega_P$ inside each valid nonoverlapping spatial window $P\in\mathcal P_{\rm valid}$ to form a regional prototype $e_P(\lambda)=|\Omega_P|^{-1}\sum_{x\in\Omega_P}e_{\rm inv}(\lambda,x)$, and minimize its distance to the closest library spectrum:
\begin{equation}
\begin{aligned}
\mathcal L_{\rm proto,dist}
&=\frac{1}{|\mathcal P_{\rm valid}|}\sum_{P\in\mathcal P_{\rm valid}}
\min_{1\le m\le C}\\
&\quad\int_{\Lambda_K}|e_P(\lambda)-\epsilon_m(\lambda)|\,\mathrm d\lambda.
\end{aligned}
\label{eq:prototype-distance}
\end{equation}

\emph{2) Cross-Band Temperature Consistency:} All spectral bands at pixel $x$ must correspond to the same physical temperature. Inverting Planck's law on $[S_x(\lambda)-(1-e_0(\lambda,x))E_0(\lambda,x)]/e_0(\lambda,x)$ yields per-band back-calculated temperatures $T_{\rm back}(\lambda,x)$. Using a binary validity mask $w_{\lambda x}\in\{0,1\}$ that excludes ill-conditioned bands, we penalize deviations from the detached valid-band mean $\bar T(x)$ using a Huber loss $\rho_{\delta_T}$:
\begin{equation}
\mathcal L_{T_{\rm bb}}=\frac{\sum_{x,\lambda}w_{\lambda x}\,\rho_{\delta_T}\!\left(T_{\rm back}(\lambda,x)-\operatorname{sg}[\bar T(x)]\right)}{\sum_{x,\lambda}w_{\lambda x}}.
\label{eq:temperature-consistency}
\end{equation}

\subsubsection{Staged Branch Updates}
Jointly updating all three branches from random initialization exacerbates $(e,T,V)$ compensation. We therefore alternate active branches in the repeating cycle $eT\to eV\to eTV\to eV$, keeping the material branch $e$ always trainable so that soft emissivity adapts smoothly across stages:
\begin{equation}
\begin{aligned}
\mathcal L^{(s)}&=\mathcal L_{\rm main}
+\mathbb I_{eV}^{(s)}\beta_T\mathcal L_{T_{\rm bb}}\\
&\quad+\mathbb I_{eTV}^{(s)}\bigl(\beta_P\mathcal L_{\rm proto,dist}+\beta_S\mathcal L_{\rm soft}\bigr).
\end{aligned}
\label{eq:stage-loss}
\end{equation}
The full main reconstruction loss $\mathcal L_{\rm main}$ remains active throughout every stage. Stage $eT$ first updates material and temperature with $V$ frozen; stage $eV$ freezes $T$ and activates $\mathcal L_{T_{\rm bb}}$; stage $eTV$ jointly updates all three branches, with $\mathcal L_{\rm proto,dist}$ constraining $T_0$ and $v_0$ via inverted emissivity while the soft-target loss $\mathcal L_{\rm soft}$ supervises the material logits using the detached target distribution $q$; and the cycle then returns to $eV$. Exact numerical stabilizers, stage-switching criteria, and loss weights are summarized in Supplementary Material Section~S1-B.

\subsection{Material-Wise Joint Physical Candidate Construction}\label{sec:candidates}
At inference, we evaluate all $C$ library materials over a local temperature grid $\mathcal T_x=[T_0(x)-1\text{ K}, T_0(x)+1\text{ K}]$ with step $0.05\text{ K}$. With material $m$ and temperature $T$ fixed, the forward model~\eqref{eq:forward-model} is linear in $v$, yielding the bounded least-squares closed-form solution over $\Lambda_K$:
\begin{equation}
\begin{aligned}
\boldsymbol A_m&=(1-\epsilon_m)(S_1-S_2),\\
\boldsymbol b_{m,T,x}&=S_x-\epsilon_m B(T)-(1-\epsilon_m)S_2,\\
v^*(m,T,x)&=\operatorname{clip}\!\left(\frac{\langle\boldsymbol A_m,\boldsymbol b_{m,T,x}\rangle}{\langle\boldsymbol A_m,\boldsymbol A_m\rangle+\varepsilon_v},0,1\right).
\end{aligned}\label{eq:analytic-v}
\end{equation}
Substituting $v^*$ into~\eqref{eq:forward-model}, we compute the integrated absolute radiance residual $R_x(m,T)=\int_{\Lambda_K}|S_x(\lambda)-\hat S_x(\lambda;m,T,v^*)|\,\mathrm d\lambda$ and form one joint physical candidate per material:
\begin{equation}
\begin{aligned}
T_m(x)&=\arg\min_{T\in\mathcal T_x} R_x(m,T),\\
v_m(x)&=v^*(m,T_m(x),x),\\
R_m(x)&=R_x(m,T_m(x)),\\
c_m(x)&=(m,T_m(x),v_m(x),R_m(x)).
\end{aligned}\label{eq:joint-candidate}
\end{equation}

To keep downstream spatial disambiguation compact, we retain the top $N=10$ candidates per pixel. Optionally, at strong-gradient locations of $v_0$, its spatial gradient magnitude provides a lightweight structural-difference penalty $D_m(x)$ relative to the candidate field $v_m(x)$:
\begin{equation}
R'_m(x)=R_m(x)+\lambda_g s_R D_m(x),
\label{eq:prefilter-score}
\end{equation}
where $s_R$ is the global residual scale and $\lambda_g=0.020$. We denote pure residual retention ($\lambda_g=0$) by $P_R$ and structure-assisted retention by $P_V$. Crucially, $R'_m(x)$ is used solely to determine which $N$ candidates enter the retained pool $\mathcal C_N(x)=\{c_m(x):m\in\mathcal M_N(x)\}$ without altering any candidate's stored physical parameters $(T_m,v_m)$ or original residual $R_m$; its effect relative to $P_R$ is quantified in Section~\ref{sec:diagnostics}.

\subsection{Multi-Scale Spatial Disambiguation Within the Fixed Pool}\label{sec:ranking}
\begin{figure*}[!t]
\centering
\includegraphics[width=0.93\textwidth]{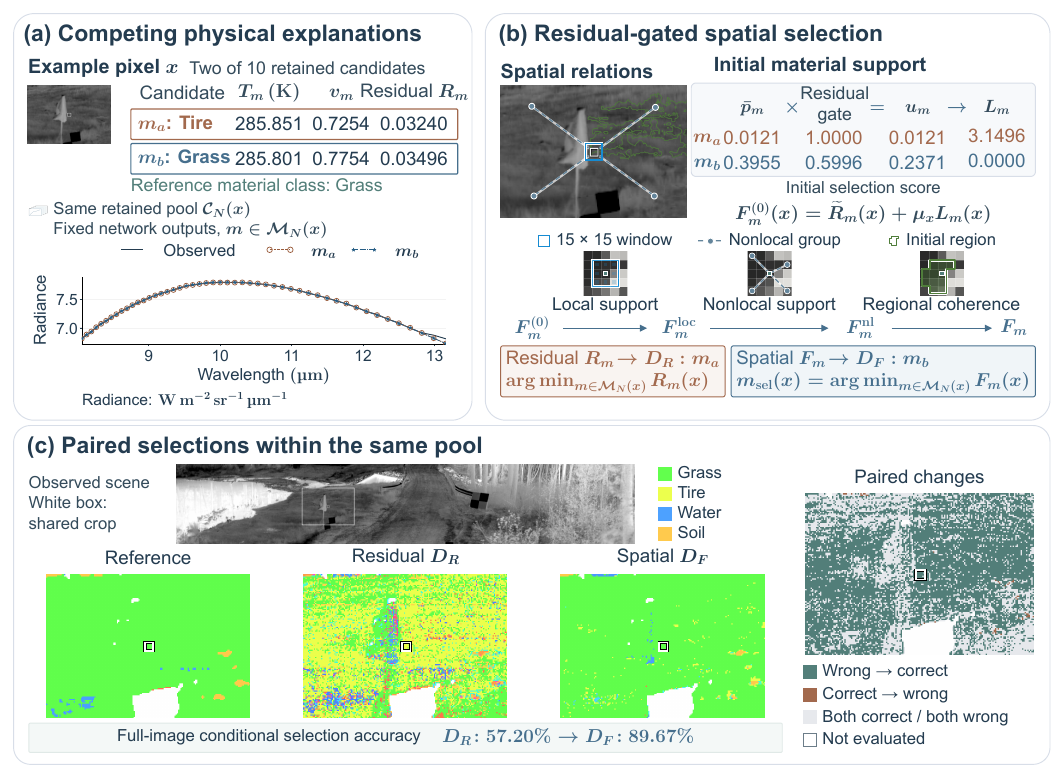}
\caption{Physical-equivalence ambiguity and multi-scale spatial disambiguation on 49-band Scene11. (a) Two of ten retained candidates at a sample pixel: Tire yields a slightly smaller radiance residual, whereas Grass matches the reference material. (b) Residual-gated initial support and sequential local, nonlocal, and regional updates shift the winner from Tire ($D_R$) to Grass ($D_F$). (c) Reference classes, selections, and paired correctness changes in a shared crop; conditional selection accuracy over the 373,973 retained-reference pixels rises from 57.20\% to 89.67\%.}\label{fig:candidate-mechanism}
\end{figure*}

Within the fixed discrete pool $\mathcal C_N(x)$, we disambiguate competing physical candidates through a four-stage sequential score update (denoted $D_F$, Fig.~\ref{fig:candidate-mechanism}) that combines a pixelwise physical residual term $\widetilde R_m(x)$ with progressively broader spatial evidence:
\begin{equation}
\begin{aligned}
F_m^{(0)}(x)&=\widetilde R_m(x)+\mu_x L_m(x),\\
F_m^{\rm loc}(x)&=F_m^{(0)}(x)+\alpha_{\rm loc}L_m^{\rm loc}(x),\\
F_m^{\rm nl}(x)&=F_m^{\rm loc}(x)+\alpha_{\rm nl}L_m^{\rm nl}(x),\\
F_m(x)&=F_m^{\rm nl}(x)-\beta_{\rm reg}\eta_m(x)Q_{r(x),m},
\end{aligned}\label{eq:spatial-candidate-score}
\end{equation}
followed by pixelwise joint candidate selection preserving each material's linked physical parameters $(T_{\rm sel},v_{\rm sel})$:
\begin{equation}
\begin{aligned}
m_{\rm sel}(x)&=\arg\min_{m\in\mathcal M_N(x)} F_m(x),\\
T_{\rm sel}(x)&=T_{m_{\rm sel}}(x).
\end{aligned}
\end{equation}
Conceptually, the three penalty terms ($L_m, L_m^{\rm loc}, L_m^{\rm nl}$) share one simple template---aggregating non-negative spatial support over initial, local, and nonlocal extents, normalizing by the pool maximum, and taking a clipped negative logarithm---while the final term adds a coherence reward within connected regions. Each component is detailed below; the frozen stage weights ($\alpha_{\rm loc}, \alpha_{\rm nl}, \beta_{\rm reg}$), cluster counts, and complexity bounds are summarized in Supplementary Material S2.

\subsubsection{Physical Residual Term and Residual-Gated Initial Support}
At each pixel $x$, let $R_{\min}(x)=\min_{j\in\mathcal M_N(x)}R_j(x)$ be the smallest candidate residual and $\Delta R_x$ the gap between the second-smallest and smallest residuals in $\mathcal M_N(x)$. Dividing the excess residual by the pixelwise 90th-percentile residual spread $s_x$ produces the dimensionless residual term in~\eqref{eq:spatial-candidate-score}:
\begin{equation}
\widetilde R_m(x)=\frac{R_m(x)-R_{\min}(x)}{s_x}.
\label{eq:residual-normalization}
\end{equation}

To prevent high network probabilities from promoting physically implausible materials, we gate the neighborhood-averaged network probability $\bar p_m(x)$ by each candidate's excess residual $R_m(x)-R_{\min}(x)$:
\begin{equation}
\begin{aligned}
u_m(x)&=\exp\!\left[-\frac{R_m(x)-R_{\min}(x)}{\tau_R}\right]\bar p_m(x),\\
&\qquad m\in\mathcal M_N(x),
\end{aligned}
\label{eq:physical-probability-support}
\end{equation}
setting $u_m(x)=0$ for $m\notin\mathcal M_N(x)$. Applying boundary-normalized Gaussian aggregation and poolwise negative-log normalization yields the initial support penalty:
\begin{equation}
\begin{aligned}
h_m(x)&=\frac{(G*u_m)(x)}{(G*\mathbf 1_\Omega)(x)},\\
L_m(x)&=-\log\operatorname{clip}_{[\varepsilon_L,1]}\!\left(\frac{h_m(x)}{\max_{j\in\mathcal M_N(x)}h_j(x)}\right).
\end{aligned}
\label{eq:initial-support-penalty}
\end{equation}
Because spatial evidence should carry greater weight when the top two physical fits are nearly tied ($\Delta R_x\to 0$), we weight $L_m(x)$ in~\eqref{eq:spatial-candidate-score} by the ambiguity-adaptive factor $\mu_x=\mu_{\min}+(\mu_{\max}-\mu_{\min})\exp(-\Delta R_x/\tau_\mu)$.

\subsubsection{Sequential Local, Nonlocal, and Regional Support}
To propagate cross-pixel consensus during the local and nonlocal updates without drifting from physical measurements, at each stage $k\in\{(0),\mathrm{loc}\}$ we form a residual-anchored propagation score $U_m^{k}(x)=F_m^{k}(x)+\gamma_{\rm gate}\widetilde R_m(x)$ and convert it into per-pixel consensus votes $a_m^{k}(x)=\exp[-(U_m^{k}(x)-\min_j U_j^{k}(x))/\tau_{\rm vote}]$ strictly over $m\in\mathcal M_N(x)$. The three spatial extents then resolve complementary scales of ambiguity:
\begin{itemize}
\item \textbf{Local support penalty ($L_m^{\rm loc}$):} Averaging the consensus votes $a_m^{(0)}$ over a local spatial neighborhood suppresses isolated pixelwise residual noise and produces $L_m^{\rm loc}$ via the same pool-normalized negative-log rule as~\eqref{eq:initial-support-penalty}, updating both $F^{\rm loc}$ and $U^{\rm loc}$.
\item \textbf{Nonlocal support penalty ($L_m^{\rm nl}$):} Spherical K-means clustering of $\ell_2$-normalized probability vectors $p_0(\cdot,x)$ at fine and coarse granularities pools the consensus votes $a_m^{\rm loc}$ across pixels with similar predicted material probabilities, forming $L_m^{\rm nl}$ via the same negative-log normalization. Candidates locked in close regional competition adopt the coarse-granularity penalty, whereas remaining candidates retain the fine-granularity penalty.
\item \textbf{Regional coherence reward ($Q_{r(x),m}$):} Four-connected components $\Omega_r$ of a spherical K-means probability partition encourage within-region label agreement based on each candidate's post-nonlocal excess score over the pixelwise minimum. Averaging truncated exponential support over $\Omega_r$ and normalizing by the region's dominant material yields $Q_{r,m}$, while the binary gate $\eta_m(x)$ activates this reward only for sufficiently large regions and competitive candidates (exact truncation and gating formulas are given in Supplementary Material S2).
\end{itemize}

\subsection{Auxiliary-Temperature-Guided Thermal Lighting Factor Re-estimation}\label{sec:vreestimate}
Within a material region, surface temperature varies slowly across space, whereas reflected environmental illumination carries high-frequency geometric texture. During pixelwise grid search~\eqref{eq:joint-candidate}, local temperature fluctuations can absorb part of this high-frequency radiance variation, attenuating interior texture in $v_{\rm sel}$. To separate these spatial scales, we average retained-candidate temperatures at each pixel and apply a $3\times 3$ spatial mean filter $\mathcal S_T$ to construct a smooth auxiliary temperature field:
\begin{equation}
\begin{aligned}
\bar T_{\rm pool}(x)&=\frac{1}{N}\sum_{m\in\mathcal M_N(x)}T_m(x),\\
T_{\rm aux}(x)&=\bigl(\mathcal S_T\bar T_{\rm pool}\bigr)(x).
\end{aligned}
\label{eq:auxiliary-temperature}
\end{equation}
Holding the spatially selected material emissivity $\epsilon_{m_{\rm sel}}$ fixed to preserve material consistency, we re-estimate the thermal lighting factor directly from the original observations via~\eqref{eq:analytic-v}:
\begin{equation}
v_{\rm out}(x)=v^*\!\left(m_{\rm sel}(x), T_{\rm aux}(x), x\right).
\label{eq:output-v}
\end{equation}
The final output tuple is $(m_{\rm sel}, T_{\rm sel}, \epsilon_{m_{\rm sel}}, v_{\rm out})$: $T_{\rm sel}$ preserves accurate pixelwise temperature estimates from joint candidate selection, while $v_{\rm out}$ restores high-frequency interior illumination structure without altering material identity. Unlike TeX-SGD's semi-global step~\cite{bao2023hadar}, which re-runs iterative nonlinear optimization on $(T,v)$ with a neighborhood temperature penalty and modifies the returned temperature, our re-estimation decouples the smoothed auxiliary temperature $T_{\rm aux}$ from the returned candidate temperature $T_{\rm sel}$ and solves $v_{\rm out}$ non-iteratively in closed form under the spatially disambiguated material emissivity.

\section{Experiments}\label{sec:experiments}
\subsection{Experimental Setup and Evaluation Protocol}
\subsubsection{Datasets and Band Configurations}
Primary training and quantitative evaluation use the HADAR database~\cite{bao2023hadar}, comprising the simulated scenes (Scene1--10) and the real-world scene Scene11 ($260\times 1500$ pixels), with dense component maps for material, temperature, and thermal lighting factor across a 30-class material library and two environmental endmembers $S_1,S_2$. As documented in the original HADAR study~\cite{bao2023hadar}, the released Scene11 reference TeX maps were estimated by TeX-SGD using a scene-specific emissivity library derived via TES and K-means clustering. In our evaluation, re-run TeX-SGD, TeX-Net, and SS-NPCI all operate over the full 30-class library, and all compared methods are evaluated against these released database reference maps with each reference class's emissivity retrieved from the full library. Because real LWIR hyperspectral observations with dense pixelwise references for material, temperature, and the thermal lighting factor are difficult to acquire and remain scarce, quantitative evaluation is conducted on Scene11 across six band configurations. To inspect visual behavior beyond Scene11, we also conduct qualitative comparisons on real scenes from the DARPA Invisible Headlights (IH) Dataset~\cite{yellin2024ih}, using 49-band radiance restored by HAIR~\cite{dai2026hair}, the HADAR 30-class library, and shared environmental endmembers averaged from manually selected sky-reflecting and background regions.

Simulated Scene1--10 data (54 bands) are spectrally aligned to Scene11's 49-band working grid from $8.06$ to $13.16\,\mu\mathrm m$ in increasing wavelength order and converted to wavelength-domain radiance. From this 49-band grid, we compute a single library-driven greedy band ranking balancing intermaterial emissivity separation and spectral redundancy~\cite{sun2019bandselection}, defining six band configurations of 49, 36, 25, 16, 9, and 4 bands whose indices are listed in Supplementary Material S1. All compared methods share identical radiance observations, band indices, and evaluation masks at every configuration, while the library-based decomposition methods additionally share the identical material library and environmental endmembers; MambaHSI takes only the radiance cube at inference. Scene11 is strictly excluded from network gradient updates for all learning-based methods. Thus, all learning-based methods are evaluated under a sim-to-real transfer setting from simulated Scene1--10 to real Scene11, while the three joint decomposition methods are additionally inspected on the real IH scenes. In this setting, SS-NPCI anchors its frozen initializer in observed brightness temperatures and resolves final estimates through the forward radiance model and shared emissivity library, keeping inference physically grounded on real observations without target-domain retraining. For input scaling, our initializer operates directly on physical radiance without z-score normalization, MambaHSI and TeX-Net at 36--4 bands compute per-band statistics strictly from the simulated Scene1--10 training scenes, and 49-band TeX-Net retains the precomputed Scene1--11 statistics from the full-band baseline setup.

\subsubsection{Compared Methods}
We compare four methods representing distinct paradigms:
\begin{itemize}
\item \textbf{TeX-SGD}~\cite{bao2023hadar}: Physics-based TeX optimization using the official CPU implementation (plus our approximate GPU implementation in runtime comparisons).
\item \textbf{TeX-Net}~\cite{bao2023hadar}: Mixed-supervision deep decomposition network (TeX-Net-H) trained on the simulated Scene1--10 scenes with ground-truth component supervision plus radiance reconstruction, evaluated via its direct outputs.
\item \textbf{MambaHSI}~\cite{li2024mambahsi}: Representative spatial--spectral state-space network for hyperspectral image classification (\texttt{hidden\_dim=128}, 30-class cross-entropy on bilinearly upsampled logits). To ensure fair cross-scene evaluation without test-image leakage, we retrain the official architecture per band configuration until convergence (Adam, lr $3\times 10^{-4}$, $256\times 256$ random crops, effective batch size 10) on the same simulated Scene1--10 scenes used by our initializer, standardizing inputs solely with training-side per-band mean and standard deviation computed on those scenes. Inference runs on the full $260\times 1500$ Scene11 image. Because MambaHSI predicts only material classes, temperature and texture columns are marked ``\textemdash''.
\item \textbf{SS-NPCI (Ours)}: Self-supervised initialization trained on the simulated Scene1--10 scenes without component ground-truth labels, followed by frozen-weight physical candidate inference and factor re-estimation.
\end{itemize}
\noindent Recent library-free continuous-emissivity solvers (e.g., TAG/SLOT~\cite{xu2026tag}) adopt different physical priors, and TeX-1500~\cite{dai2026tex1500} provides paired LWIR hyperspectral observations with continuous emissivity and texture supervision whose targets differ from our discrete library labels and two-endmember lighting factor; our quantitative tables therefore focus on methods sharing the discrete-library two-endmember formulation alongside an external spatial--spectral classifier (MambaHSI) under the identical cross-scene split.

\subsubsection{Evaluation Metrics and Timing}
Material identification and temperature/emissivity errors are evaluated over the fixed reference non-sky set of 380,781 pixels, where non-sky pixels predicted as sky count as errors. We report overall accuracy (OA), average accuracy (AA)---defined as the mean class recall over the reference classes present in the evaluation set---macro-averaged F1, and temperature MAE in K. Although all classifiers predict over the full 30-class library, five reference material classes appear in Scene11's fixed non-sky evaluation set: Soil, Grass, Water, Bark, and Concrete; AA and Macro F1 average equally over these five present classes. Interior thermal-illumination texture is evaluated on eroded reference-material interior masks shared across methods using three metrics weighted by class interior pixel counts: edge-matching F1 (Edge F1), which matches 90th-percentile Sobel gradient edges within a $3\times 3$ pixel tolerance; structural similarity index (SSIM)~\cite{wang2004ssim}; and gradient-magnitude cosine similarity $C_g$. Complete metric definitions and supplementary error metrics---mean intersection over union (mIoU), Cohen's $\kappa$, and emissivity root-mean-square error (RMSE)---are provided in Supplementary Material S1 and S3. Runtime is measured on an AMD Ryzen 9 7945HX CPU and NVIDIA RTX 4090 Laptop GPU. In all tables, best and second-best values per configuration are shown in \textbf{bold} and \underline{underlined}, respectively.

\subsection{Complete-System Comparison Across Six Band Configurations}\label{sec:system-evaluation}
\begin{figure*}[!t]
\centering
\includegraphics[width=0.93\textwidth]{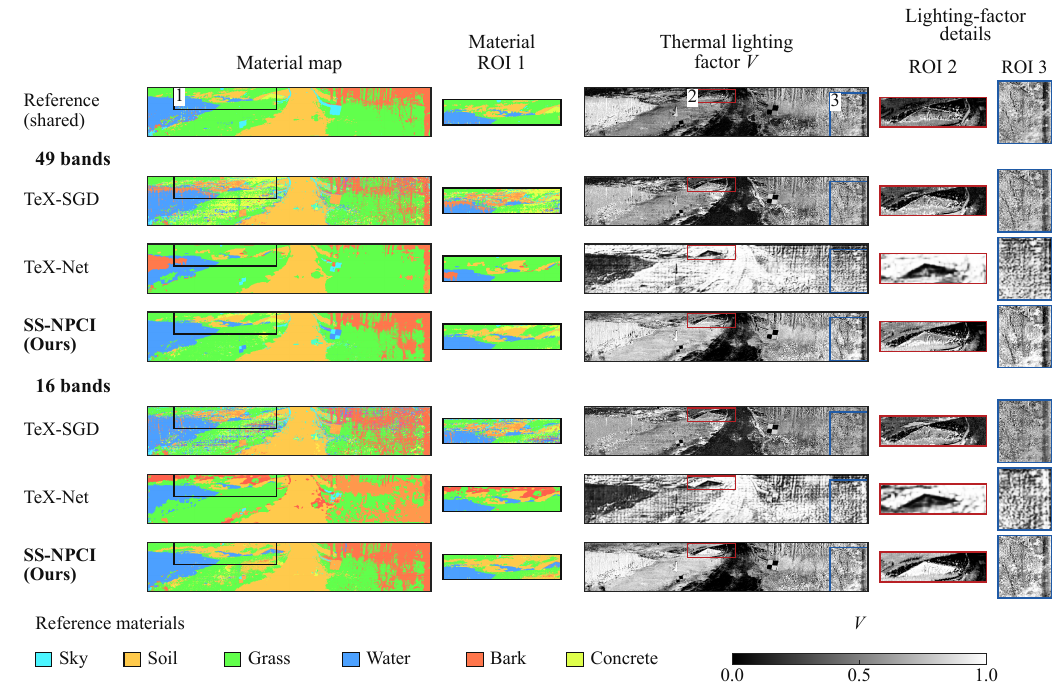}
\caption{Qualitative comparison of the three joint decomposition methods on HADAR Scene11 at 49 and 16 bands. Columns show material maps (panorama and region of interest [ROI] 1) and thermal lighting factor $V$ (panorama, bridge-opening ROI 2, and vegetation ROI 3) under shared crops, library palette, and $[0,1]$ grayscale range.}\label{fig:system-results}
\end{figure*}

Tables~\ref{tab:budget-oa} and~\ref{tab:budget-edge} compare all methods across the six band configurations, with qualitative maps in Fig.~\ref{fig:system-results} and paired quality--runtime curves in Fig.~\ref{fig:budget-efficiency}.

\begin{table*}[!t]
\centering\caption{Material identification and temperature errors across six band configurations on the fixed Scene11 non-sky evaluation set (380,781 pixels). MambaHSI$^{\dagger}$ is trained with supervised material labels and does not estimate temperature (\textemdash). Best and second-best values within each configuration are \textbf{bold} and \underline{underlined}.}\label{tab:budget-oa}
\tablefont\setlength{\tabcolsep}{4pt}
\begin{tabularx}{\textwidth}{@{}>{\raggedright\arraybackslash}p{2.7cm}*{8}{R}@{}}\toprule
Method & \multicolumn{4}{c}{49 bands} & \multicolumn{4}{c}{36 bands} \\
\cmidrule(lr){2-5}\cmidrule(lr){6-9}
 & OA (\%)$\uparrow$ & AA (\%)$\uparrow$ & Macro F1 (\%)$\uparrow$ & \makecell{$T$ MAE\\(K)}$\downarrow$ & OA (\%)$\uparrow$ & AA (\%)$\uparrow$ & Macro F1 (\%)$\uparrow$ & \makecell{$T$ MAE\\(K)}$\downarrow$ \\\midrule
TeX-SGD & 64.27 & \underline{62.62} & \underline{72.12} & \underline{0.1980} & 67.04 & \underline{63.67} & \textbf{71.55} & \textbf{0.1986} \\
TeX-Net & \underline{77.68} & 48.46 & 50.38 & 0.9191 & \textbf{80.34} & 52.87 & 53.03 & 0.7952 \\
MambaHSI$^{\dagger}$ & 61.37 & 34.18 & 31.76 & \textemdash & 67.33 & 36.81 & 34.86 & \textemdash \\
SS-NPCI (Ours) & \textbf{88.07} & \textbf{83.45} & \textbf{85.43} & \textbf{0.1851} & \underline{75.96} & \textbf{68.65} & \underline{70.88} & \underline{0.2088} \\
\midrule
Method & \multicolumn{4}{c}{25 bands} & \multicolumn{4}{c}{16 bands} \\
\cmidrule(lr){2-5}\cmidrule(lr){6-9}
 & OA (\%)$\uparrow$ & AA (\%)$\uparrow$ & Macro F1 (\%)$\uparrow$ & \makecell{$T$ MAE\\(K)}$\downarrow$ & OA (\%)$\uparrow$ & AA (\%)$\uparrow$ & Macro F1 (\%)$\uparrow$ & \makecell{$T$ MAE\\(K)}$\downarrow$ \\\midrule
TeX-SGD & 58.08 & \underline{59.26} & \underline{66.31} & \underline{0.2204} & 59.72 & \underline{60.32} & \textbf{64.63} & \underline{0.2053} \\
TeX-Net & \underline{72.86} & 50.55 & 52.49 & 0.8880 & \underline{61.64} & 44.86 & 49.07 & 0.6885 \\
MambaHSI$^{\dagger}$ & 70.37 & 37.38 & 34.90 & \textemdash & 56.53 & 32.56 & 31.79 & \textemdash \\
SS-NPCI (Ours) & \textbf{84.05} & \textbf{71.99} & \textbf{68.88} & \textbf{0.1978} & \textbf{76.68} & \textbf{64.44} & \underline{63.22} & \textbf{0.2019} \\
\midrule
Method & \multicolumn{4}{c}{9 bands} & \multicolumn{4}{c}{4 bands} \\
\cmidrule(lr){2-5}\cmidrule(lr){6-9}
 & OA (\%)$\uparrow$ & AA (\%)$\uparrow$ & Macro F1 (\%)$\uparrow$ & \makecell{$T$ MAE\\(K)}$\downarrow$ & OA (\%)$\uparrow$ & AA (\%)$\uparrow$ & Macro F1 (\%)$\uparrow$ & \makecell{$T$ MAE\\(K)}$\downarrow$ \\\midrule
TeX-SGD & 38.87 & \underline{40.61} & \underline{48.17} & \underline{0.2028} & 31.63 & 24.45 & 30.89 & \underline{0.2177} \\
TeX-Net & 63.41 & 36.83 & 34.99 & 0.5368 & 55.00 & \underline{34.64} & \underline{38.97} & 0.5650 \\
MambaHSI$^{\dagger}$ & \underline{69.33} & 34.89 & 32.64 & \textemdash & \textbf{60.63} & 33.75 & 32.19 & \textemdash \\
SS-NPCI (Ours) & \textbf{71.13} & \textbf{52.76} & \textbf{53.96} & \textbf{0.1992} & \underline{58.13} & \textbf{38.91} & \textbf{45.18} & \textbf{0.2031} \\
\bottomrule\end{tabularx}
\end{table*}

\begin{table*}[!htbp]
\centering\caption{Interior thermal-illumination texture structure across six band configurations for the three joint decomposition methods that output $V$ (evaluated within eroded reference-material interiors). Ranking conventions follow Table~\ref{tab:budget-oa}.}\label{tab:budget-edge}
\tablefont\setlength{\tabcolsep}{4pt}
\begin{tabularx}{\textwidth}{@{}>{\raggedright\arraybackslash}p{2.7cm}*{9}{R}@{}}\toprule
Method & \multicolumn{3}{c}{49 bands} & \multicolumn{3}{c}{36 bands} & \multicolumn{3}{c}{25 bands} \\
\cmidrule(lr){2-4}\cmidrule(lr){5-7}\cmidrule(lr){8-10}
 & Edge F1$\uparrow$ & SSIM$\uparrow$ & $C_g\uparrow$ & Edge F1$\uparrow$ & SSIM$\uparrow$ & $C_g\uparrow$ & Edge F1$\uparrow$ & SSIM$\uparrow$ & $C_g\uparrow$ \\\midrule
TeX-SGD & \underline{0.7597} & \underline{0.3955} & \underline{0.8113} & \underline{0.7318} & \underline{0.3647} & \textbf{0.7990} & \underline{0.6459} & \underline{0.2815} & \underline{0.7654} \\
TeX-Net & 0.3633 & -0.0159 & 0.6129 & 0.3724 & -0.0201 & 0.6248 & 0.3510 & -0.0257 & 0.6164 \\
SS-NPCI (Ours) & \textbf{0.8336} & \textbf{0.4763} & \textbf{0.8361} & \textbf{0.7758} & \textbf{0.4199} & \underline{0.7980} & \textbf{0.8208} & \textbf{0.4595} & \textbf{0.8272} \\
\midrule
Method & \multicolumn{3}{c}{16 bands} & \multicolumn{3}{c}{9 bands} & \multicolumn{3}{c}{4 bands} \\
\cmidrule(lr){2-4}\cmidrule(lr){5-7}\cmidrule(lr){8-10}
 & Edge F1$\uparrow$ & SSIM$\uparrow$ & $C_g\uparrow$ & Edge F1$\uparrow$ & SSIM$\uparrow$ & $C_g\uparrow$ & Edge F1$\uparrow$ & SSIM$\uparrow$ & $C_g\uparrow$ \\\midrule
TeX-SGD & \underline{0.6950} & \underline{0.3203} & \underline{0.7800} & \underline{0.6922} & \underline{0.2399} & \underline{0.7665} & \underline{0.6245} & \underline{0.1795} & \underline{0.7388} \\
TeX-Net & 0.3234 & -0.0287 & 0.6334 & 0.3075 & -0.0619 & 0.6201 & 0.3446 & -0.0566 & 0.5919 \\
SS-NPCI (Ours) & \textbf{0.8183} & \textbf{0.4418} & \textbf{0.8277} & \textbf{0.8281} & \textbf{0.4586} & \textbf{0.8315} & \textbf{0.8089} & \textbf{0.3749} & \textbf{0.8182} \\
\bottomrule\end{tabularx}
\end{table*}

\subsubsection{Material Identification}
Table~\ref{tab:budget-oa} shows that SS-NPCI ranks first in AA across all six band configurations and leads in OA and Macro F1 in four each. Averaged over the six configurations, SS-NPCI ranks first in every material metric, reaching 75.67\% OA, 63.37\% AA, and 64.59\% Macro F1---ahead of the strongest competing average by 7.18, 11.55, and 5.64 percentage points, respectively. At 49 bands, it reaches 88.07\% OA and 83.45\% AA, outperforming TeX-Net, TeX-SGD, and MambaHSI in OA by 10.39, 23.80, and 26.70 percentage points. From 49 down to 4 bands, OA decreases from 64.27\% to 31.63\% for TeX-SGD and from 88.07\% to 58.13\% for SS-NPCI, leaving SS-NPCI at a consistently higher OA level across the reduced-band range. At 36 bands, TeX-Net attains the highest OA (80.34\%), while SS-NPCI still leads in AA at 68.65\% and remains closely competitive in Macro F1.

Comparing against the supervised spatial--spectral classifier MambaHSI reveals a pronounced gap in class-balanced identification. Although MambaHSI attains competitive OA at 9 and 4 bands (69.33\% and 60.63\%), its AA stays confined to 32.56\%--37.38\% and its Macro F1 to 31.76\%--34.90\% across all configurations. Under this cross-scene spectral shift without library constraints, MambaHSI favors area-dominant background classes at the expense of minority materials. Anchored by the shared emissivity library, SS-NPCI preserves clear advantages in class-balanced accuracy even at 4 bands---exceeding MambaHSI by 5.16 percentage points in AA, 12.99 in Macro F1, and 8.60 in mIoU in Supplementary Material S3---while jointly recovering temperature and the thermal lighting factor.

\subsubsection{Temperature, Emissivity, and Interior Texture}
Across all six configurations, SS-NPCI maintains temperature MAEs within 0.1851--0.2088 K, ranking lowest in five (Table~\ref{tab:budget-oa}) and averaging 0.1993 K compared with 0.2071 K for TeX-SGD and 0.7321 K for TeX-Net. In Supplementary Material S3, it also maintains low emissivity RMSE (0.0303--0.0854) across all six configurations, ranking lowest at 16 and 9 bands and substantially below TeX-SGD throughout.

In interior thermal-illumination texture (Table~\ref{tab:budget-edge}), SS-NPCI ranks first in Edge F1 and SSIM across all six configurations and leads in $C_g$ in five, averaging 0.8143 Edge F1, 0.4385 SSIM, and 0.8231 $C_g$ versus 0.6915, 0.2969, and 0.7768 for TeX-SGD. Visually (Fig.~\ref{fig:system-results}), SS-NPCI produces contiguous material partitions in ROI 1 and crisp bridge-opening (ROI 2) and vegetation (ROI 3) illumination textures at both 49 and 16 bands, where fine variations are less distinct in the TeX-Net outputs; even at 4 bands, its auxiliary-temperature-guided closed-form re-estimation retains 0.8089 Edge F1 and 0.3749 SSIM.

\subsubsection{Runtime and Quality--Time Tradeoff}
\begin{figure*}[!t]
\centering
\includegraphics[width=\textwidth]{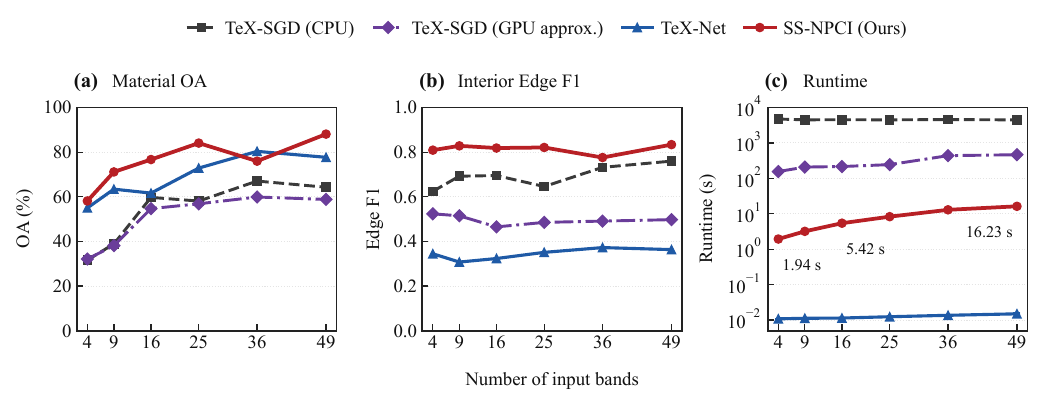}
\caption{Paired recovery quality and runtime across six band configurations for the joint decomposition methods: (a) material OA, (b) interior Edge F1, and (c) mean runtime $\pm$ standard deviation on a logarithmic axis. SS-NPCI timing covers the complete inference pipeline.}\label{fig:budget-efficiency}
\end{figure*}

Fig.~\ref{fig:budget-efficiency} pairs recovery quality against wall-clock runtime for the three joint decomposition methods. At 49 bands, direct TeX-Net inference is the fastest at 0.015 s per frame; complete SS-NPCI inference takes 16.229 s (falling to 1.937 s at 4 bands), compared with 464.059 s for approximate GPU TeX-SGD and 4467.253 s for CPU TeX-SGD---delivering a $28.6\times$ speedup over approximate GPU TeX-SGD and a $275.3\times$ speedup over CPU TeX-SGD while achieving higher material OA and interior Edge F1 on Scene11 (complete timing tables are provided in Supplementary Material S4).

\subsection{Role of Search-Oriented Initialization}\label{sec:init-evaluation}
\begin{figure*}[!t]
\centering
\includegraphics[width=\textwidth]{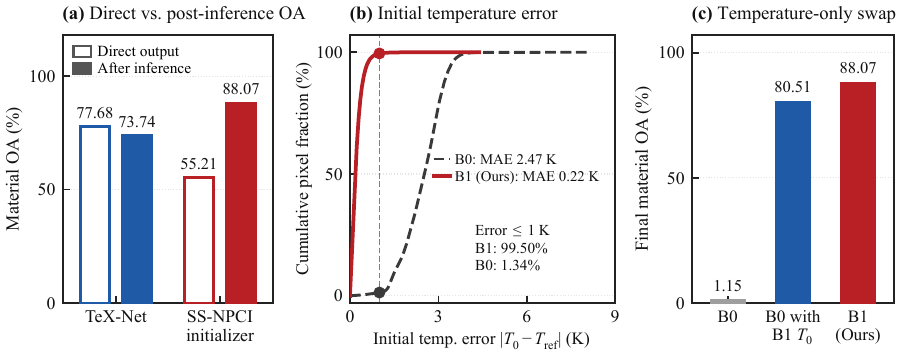}
\caption{Initialization mechanism diagnostics at 49 bands. (a) Direct versus post-inference OA ranking reversal between TeX-Net and our initializer. (b) Cumulative distribution of initial temperature error showing $\pm 1\text{ K}$ search-interval coverage for fixed $[250,380]\text{ K}$ window B0 (1.34\%) versus brightness-temperature-anchored B1 (99.50\%). (c) Final OA when replacing only B0's initial temperature $T_0$ with B1's prediction (1.15\% $\to$ 80.51\%, versus 88.07\% for full B1).}\label{fig:initialization-results}
\end{figure*}

To verify that initialization must be evaluated jointly with downstream physical inference, Table~\ref{tab:init} and Fig.~\ref{fig:initialization-results}(a) compare TeX-Net and our self-supervised initializer on 49-band Scene11 under identical downstream search and spatial selection rules (each retaining its own temperature parameterization). With the same downstream physical search and spatial selection procedure, OA changes from 77.68\% to 73.74\% for TeX-Net initialization and rises from 55.21\% to 88.07\% for SS-NPCI initialization, while temperature MAE improves for both, decreasing from 0.9191 to 0.3452 K and from 0.2244 to 0.1851 K, respectively. Furthermore, replacing only TeX-Net's initial temperature or only its material probabilities with our initializer's outputs raises TeX-Net's post-inference OA from 73.74\% to 81.18\% and 78.85\%, respectively, confirming that both search centers and probability distributions contribute to final disambiguation.

\begin{table}[!t]
\centering\caption{Direct predictions (subscript 0) versus post-inference results (subscript $f$) and initialization-source swaps on 49-band Scene11 under shared inference rules.}\label{tab:init}
\tablefont\setlength{\tabcolsep}{4pt}
\begin{tabularx}{\columnwidth}{@{}Lrrrr@{}}\toprule
Initializer & \makecell{OA$_0$\\(\%)$\uparrow$} & \makecell{MAE$_{T,0}$\\(K)$\downarrow$} & \makecell{OA$_f$\\(\%)$\uparrow$} & \makecell{MAE$_{T,f}$\\(K)$\downarrow$} \\\midrule
TeX-Net & \textbf{77.68} & \underline{0.9191} & 73.74 & 0.3452 \\
TeX-Net + our $T_0$ & \textemdash & \textemdash & \underline{81.18} & \textbf{0.1843} \\
TeX-Net + our $p_0$ & \textemdash & \textemdash & 78.85 & 0.3432 \\
SS-NPCI initializer & \underline{55.21} & \textbf{0.2244} & \textbf{88.07} & \underline{0.1851} \\
\bottomrule\end{tabularx}
\end{table}

Table~\ref{tab:init-ablation} and Fig.~\ref{fig:initialization-results}(b)--(c) ablate the three initialization design choices at 49 bands:
\begin{enumerate}
\item \emph{Temperature window:} Mapping $T_0$ through an unanchored fixed $[250,380]\text{ K}$ window (B0) incurs a 2.47 K initial temperature MAE that places most reference temperatures outside the $\pm 1\text{ K}$ local search interval (1.34\% coverage); replacing it with brightness-temperature-anchored B1 raises coverage to 99.50\%, and swapping only $T_0$ from B1 into B0 raises final OA from 1.15\% to 80.51\%.
\item \emph{Self-supervised losses:} Removing any of the three reconstruction terms ($\mathcal L_{\rm abs},\mathcal L_{\rm d1},\mathcal L_{\rm d2}$) or physical constraints ($\mathcal L_{\rm proto,dist},\mathcal L_{\rm soft},\mathcal L_{T_{\rm bb}}$) degrades final OA by at least 14.09 percentage points; in particular, removing the second-derivative term $\mathcal L_{\rm d2}$---which enforces spectral-curvature alignment beyond amplitude matching---reduces final material OA from 88.07\% to 10.81\%.
\item \emph{Staged updates:} Alternating branch updates (J0) prevent competing branches from destabilizing one another during early self-supervised training, outperforming all-branch joint training with global-step loss curricula (J1) by 13.10 percentage points in final OA (88.07\% vs. 74.97\%).
\end{enumerate}

\begin{table}[!t]
\centering\caption{Initialization ablations at 49 bands under shared inference rules: (a) fixed $[250,380]\text{ K}$ (B0) vs. adaptive (B1) temperature window, (b) individual loss removals, and (c) staged (J0) vs. joint (J1) training.}\label{tab:init-ablation}
\tablefont\setlength{\tabcolsep}{3.5pt}
\begin{tabularx}{\columnwidth}{@{}Lrrr@{}}\toprule
\multicolumn{4}{c}{(a) Temperature parameterization} \\
Configuration & \makecell{Initial MAE\\(K)$\downarrow$} & \makecell{$\pm1$ K cov.\\(\%)$\uparrow$} & Final OA (\%)$\uparrow$ \\\midrule
B0: Fixed window & \underline{2.4662} & \underline{1.34} & \underline{1.15} \\
B1: Adaptive (ours) & \textbf{0.2244} & \textbf{99.50} & \textbf{88.07} \\
\bottomrule\end{tabularx}
\par\smallskip
\begin{tabularx}{\columnwidth}{@{}Lrrrr@{}}\toprule
\multicolumn{5}{c}{(b) Training objectives (post-inference metrics)} \\
Configuration & OA (\%)$\uparrow$ & \makecell{$T$ MAE\\(K)$\downarrow$} & Edge F1$\uparrow$ & SSIM$\uparrow$ \\\midrule
Full training & \textbf{88.07} & \textbf{0.1851} & \underline{0.8336} & \underline{0.4763} \\
Without $\mathcal L_{\rm abs}$ & 66.00 & 0.1913 & 0.8194 & 0.4730 \\
Without $\mathcal L_{\rm d1}$ & 56.41 & 0.1950 & 0.8324 & 0.4673 \\
Without $\mathcal L_{\rm d2}$ & 10.81 & 0.3339 & 0.6659 & 0.2705 \\
Without $\mathcal L_{\rm proto,dist}$ & 68.00 & 0.2094 & 0.8002 & 0.4427 \\
Without $\mathcal L_{\rm soft}$ & \underline{73.98} & 0.2050 & 0.8144 & 0.4537 \\
Without $\mathcal L_{T_{\rm bb}}$ & 66.75 & \underline{0.1872} & \textbf{0.8373} & \textbf{0.4804} \\
\bottomrule\end{tabularx}
\par\smallskip
\begin{tabularx}{\columnwidth}{@{}Lrrrr@{}}\toprule
\multicolumn{5}{c}{(c) Training schedules (post-inference metrics)} \\
Configuration & OA (\%)$\uparrow$ & \makecell{$T$ MAE\\(K)$\downarrow$} & Edge F1$\uparrow$ & SSIM$\uparrow$ \\\midrule
J0: Staged (ours) & \textbf{88.07} & \textbf{0.1851} & \textbf{0.8336} & \underline{0.4763} \\
J1: Joint & \underline{74.97} & \underline{0.1862} & \underline{0.8297} & \textbf{0.4768} \\
\bottomrule\end{tabularx}
\end{table}

\subsection{Fixed-Pool Spatial Disambiguation Diagnostics}\label{sec:diagnostics}
\begin{figure*}[!t]
\centering
\includegraphics[width=\textwidth]{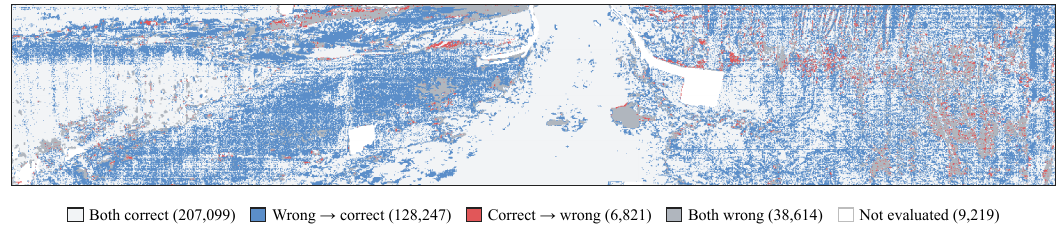}
\caption{Paired material-selection changes within the fixed 49-band $P_V$ candidate pool when upgrading from minimum-residual selection ($D_R$, 56.18\% OA) to multi-scale spatial selection ($D_F$, 88.07\% OA), yielding 121,426 net pixel corrections.}\label{fig:candidate-results}
\end{figure*}

To separate candidate retention from within-pool selection, we decompose $\mathrm{OA}(\%) = \mathrm{Ret}_N(\%) \cdot A_{\rm cond}(\%) / 100$, where $\mathrm{Ret}_N$ is the fraction of pixels whose pool contains the reference material and $A_{\rm cond}$ is the conditional selection accuracy among those pixels. Table~\ref{tab:pool} crosses pure residual retention ($P_R$) and structure-assisted retention ($P_V$) with minimum-residual selection ($D_R$) and multi-scale spatial selection ($D_F$) at 49 bands. Both pools retain the reference material on $\approx 98.2\%$ of pixels, yet $D_R$ selects it on only 57.2\%, showing that selecting the wrong retained candidate is far more common than omitting the reference material. Within the exact same $P_V$ pool, $D_F$ raises $A_{\rm cond}$ to 89.67\% and OA from 56.18\% to 88.07\%, yielding 128,247 corrections against 6,821 regressions for a net gain of 121,426 pixels (Fig.~\ref{fig:candidate-results}).

Stratifying pixels by the relative residual gap $g_{\rm rel}=(R_{(2)}-R_{(1)})/(R_{(1)}+R_{(2)})$ between the top two library candidates shows that on the most ambiguous group with $g_{\rm rel}<0.1$, covering 71.27\% of evaluation pixels, upgrading from minimum-residual selection $D_R$ to multi-scale spatial selection $D_F$ within the same $P_V$ pool raises OA from 44.69\% to 85.74\% and accounts for 111,415 of the 121,426 net corrections. By contrast, $P_V$ contributes only +0.38 percentage points over $P_R$ under $D_F$, moving OA from 87.69\% to 88.07\% and confirming that spatial disambiguation rather than pre-filtering drives the accuracy gain. At 16 bands, replacing $D_R$ with $D_F$ in the same candidate pool similarly raises overall OA from 49.06\% to 76.68\%.

\begin{table}[!t]
\centering\caption{Reference-material retention rate ($\mathrm{Ret}_N$), conditional selection accuracy ($A_{\rm cond}$), and OA at 49 bands.}\label{tab:pool}
\tablefont\setlength{\tabcolsep}{4pt}
\begin{tabularx}{\columnwidth}{@{}Lrrr@{}}\toprule
Configuration & $\mathrm{Ret}_N$ (\%)$\uparrow$ & $A_{\rm cond}$ (\%)$\uparrow$ & OA (\%)$\uparrow$ \\\midrule
$P_R+D_R$ & \underline{98.20} & 57.21 & 56.18 \\
$P_R+D_F$ & \underline{98.20} & \underline{89.30} & \underline{87.69} \\
$P_V+D_R$ & \textbf{98.21} & 57.20 & 56.18 \\
$P_V+D_F$ (ours) & \textbf{98.21} & \textbf{89.67} & \textbf{88.07} \\
\bottomrule\end{tabularx}
\end{table}

Table~\ref{tab:label-control} further compares $D_F$ against two spatial baselines: majority-label smoothing applied as label postprocessing on the $D_R$ map (without enforcing pool membership), and a graph-cut Potts energy optimizer~\cite{boykov2001graphcuts} operating within the exact same $P_V$ pool, normalized residuals, and probability affinities (reporting the highest-OA Potts configuration across a predefined parameter grid). $D_F$ outperforms the best Potts solution by 22.67 percentage points in OA (88.07\% vs. 65.40\%) and leads in AA and Macro F1, demonstrating the advantage of residual-gated multi-scale support over pairwise label smoothing.

\begin{table}[!t]
\centering\caption{Material-label postprocessing and fixed-pool spatial-selection controls at 49 bands.}\label{tab:label-control}
\tablefont\setlength{\tabcolsep}{4pt}
\begin{tabularx}{\columnwidth}{@{}Lrrr@{}}\toprule
Configuration & OA (\%)$\uparrow$ & AA (\%)$\uparrow$ & Macro F1 (\%)$\uparrow$ \\\midrule
$D_R$: Residual only & 56.18 & 60.95 & 68.61 \\
Majority-label smoothing & 62.23 & 66.88 & 74.41 \\
Potts (best in grid) & \underline{65.40} & \underline{76.35} & \underline{77.84} \\
$D_F$: Multi-scale spatial (ours) & \textbf{88.07} & \textbf{83.45} & \textbf{85.43} \\
\bottomrule\end{tabularx}
\end{table}

\subsection{Auxiliary-Temperature-Guided Factor Re-estimation Controls}\label{sec:v-evaluation}
\begin{figure*}[!t]
\centering
\includegraphics[width=0.97\textwidth]{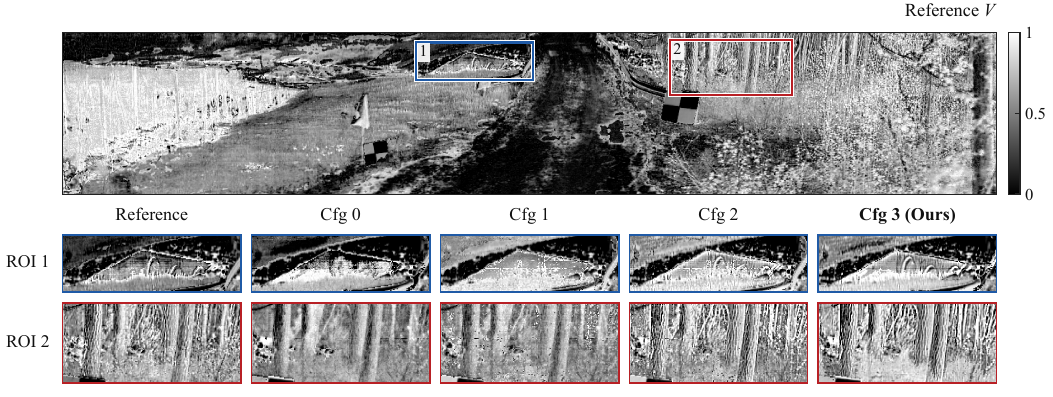}
\caption{Interior thermal-illumination texture recovery at 49 bands for Cfg 0--3, showing the Reference $V$ panorama and bridge-opening (ROI 1) / trunk (ROI 2) crops across Reference and Cfg 0--3 under a shared $[0,1]$ display range.}\label{fig:v-structure-results}
\end{figure*}

To isolate the contributions of auxiliary-temperature smoothing and holding $m_{\rm sel}$ fixed, Table~\ref{tab:v} and Fig.~\ref{fig:v-structure-results} compare four configurations that return identical $(m_{\rm sel}, T_{\rm sel}, \epsilon_{m_{\rm sel}})$ and differ only in how $v_{\rm out}$ is computed: Cfg 0 retains candidate factor $v_{\rm sel}$; Cfg 1 and Cfg 2 re-search the full library at unsmoothed $\bar T_{\rm pool}$ and $3\times 3$-smoothed $T_{\rm aux}$, respectively; and Cfg 3 (ours) holds $m_{\rm sel}$ fixed at $T_{\rm aux}$.

At 49 bands, Cfg 3 raises Edge F1 from 0.7169 to 0.8336 and SSIM from 0.3523 to 0.4763 over Cfg 0. Comparing Cfg 2 against Cfg 1 confirms the benefit of temperature smoothing (+0.1097 Edge F1), while comparing Cfg 3 against Cfg 2 at the same $T_{\rm aux}$ shows that holding the spatially selected material emissivity fixed---preventing pixelwise emissivity switching from injecting artificial texture jumps---yields a further +0.0779 gain in Edge F1 and +0.1190 in SSIM. Visually (Fig.~\ref{fig:v-structure-results}), Cfg 3 restores both bridge-opening geometry (ROI 1) and longitudinal trunk striations (ROI 2) most faithfully. Consistent gains hold with fewer bands: at 16 bands, Cfg 3 increases Edge F1 from 0.6473 to 0.8183 and SSIM from 0.2837 to 0.4418 relative to Cfg 0.

\begin{table}[!t]
\centering\caption{Thermal lighting factor re-estimation controls at 49 bands (identical $m_{\rm sel},T_{\rm sel},\epsilon_{m_{\rm sel}}$ across all rows).}\label{tab:v}
\tablefont\setlength{\tabcolsep}{4pt}
\begin{tabularx}{\columnwidth}{@{}Lrrr@{}}\toprule
Configuration & Edge F1$\uparrow$ & SSIM$\uparrow$ & $C_g\uparrow$ \\\midrule
Cfg 0: Candidate $v_{\rm sel}$ & 0.7169 & 0.3523 & 0.7975 \\
Cfg 1: Full-lib, unsmoothed $\bar T_{\rm pool}$ & 0.6460 & 0.2815 & 0.7555 \\
Cfg 2: Full-lib, smoothed $T_{\rm aux}$ & \underline{0.7557} & \underline{0.3573} & \underline{0.8021} \\
Cfg 3: Fixed $m_{\rm sel}$, $T_{\rm aux}$ (ours) & \textbf{0.8336} & \textbf{0.4763} & \textbf{0.8361} \\
\bottomrule\end{tabularx}
\end{table}

\subsection{Qualitative Comparison on the IH Dataset}
\begin{figure*}[!t]
\centering
\includegraphics[width=0.95\textwidth]{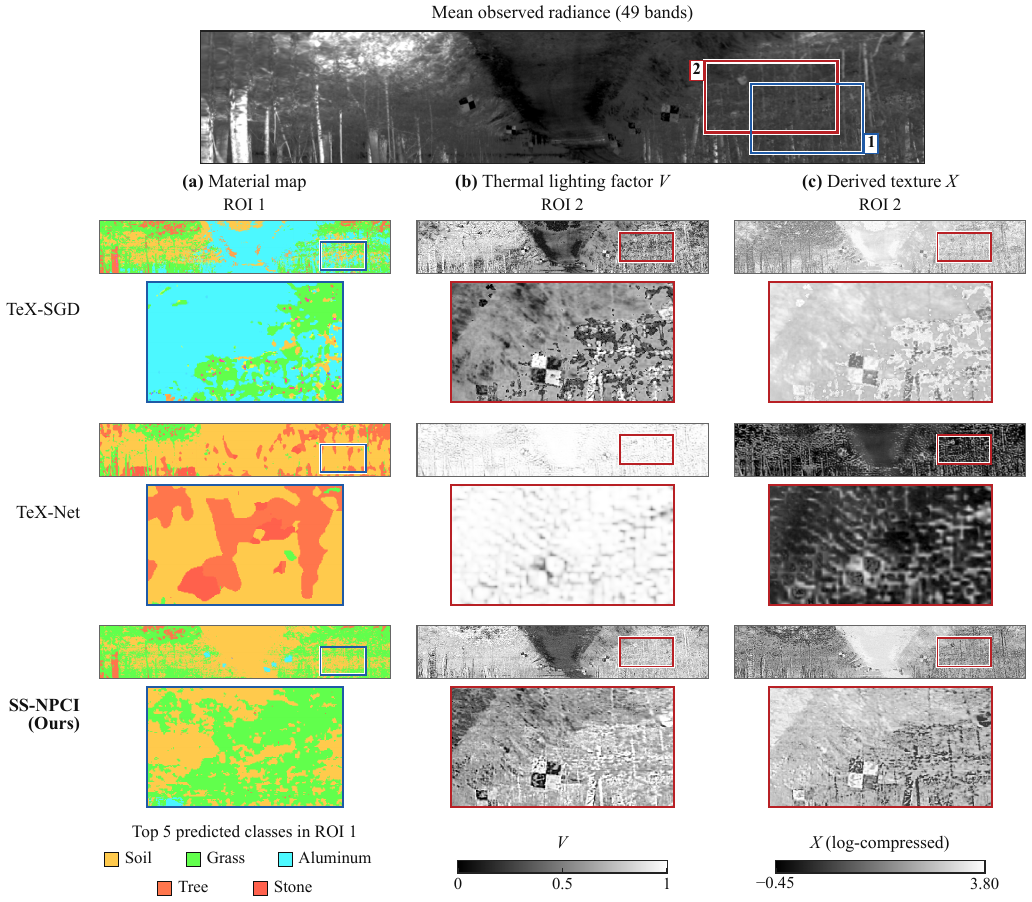}
\caption{Qualitative comparison of the three joint decomposition methods on a real IH Dataset scene (49-band HAIR-processed radiance, without dense references). Columns (a)--(c) show material maps, thermal lighting factor $V$, and derived texture $X$ under shared crops, palette, and display ranges.}\label{fig:real}
\end{figure*}

Fig.~\ref{fig:real} visually compares the three joint decomposition methods on a real 49-band IH Dataset scene~\cite{yellin2024ih} processed by HAIR~\cite{dai2026hair}, displaying material maps, $V$, and HADAR-distilled texture $X$~\cite{bao2023hadar} under identical crops and display ranges (two additional scenes are provided in Supplementary Material S4). Because dense component references are unavailable for these scenes, this comparison evaluates qualitative spatial coherence and texture detail under shared environmental endmembers derived from manually selected regions. In ROI 1, TeX-SGD assigns aluminum to the lower-left ground region, TeX-Net assigns tree patches within the ground area, and SS-NPCI assigns soil and grass labels across that region. In $V$ and $X$, SS-NPCI clearly delineates tonal contrast between road and vegetation, intensity structure inside the square calibration target, and trunk contours in ROI 2.

\section{Conclusion}\label{sec:conclusion}
We presented Self-Supervised Network-Guided Physical Candidate Inference (SS-NPCI) for reduced-band LWIR hyperspectral material identification and interior thermal-illumination texture recovery. Addressing the physical-equivalence ambiguity that intensifies as spectral bands are reduced, SS-NPCI integrates search-oriented self-supervised initialization, joint physical candidate construction with residual-gated sequential multi-scale spatial scoring, and auxiliary-temperature-guided thermal lighting factor re-estimation. Across six controlled band configurations from 49 down to 4 bands on the real HADAR Scene11 observation, SS-NPCI ranks first in AA across every configuration and leads in OA and Macro F1 in four each compared with TeX-SGD, TeX-Net, and supervised MambaHSI, achieving the highest six-configuration averages in all material metrics (75.67\% OA, 63.37\% AA, and 64.59\% Macro F1). Among the three joint decomposition methods, it achieves the highest interior Edge F1 and SSIM across all six configurations (averaging 0.8143 and 0.4385) and the lowest temperature MAE in five (averaging 0.1993 K), while running $28.6\times$ and $275.3\times$ faster than approximate GPU and CPU TeX-SGD at 49 bands. Controlled diagnostics further verify that brightness-temperature-anchored initialization, fixed-pool multi-scale spatial disambiguation, and auxiliary-temperature-guided closed-form re-estimation each resolve a distinct bottleneck in the decomposition pipeline.

\emph{Limitations and Future Work:} The current framework assumes a known discrete material library and externally provided environmental endmembers. Quantitative real-world evaluation is presently constrained to six band configurations of a single public scene, HADAR Scene11, complemented by qualitative IH Dataset inspection without dense references. Future work will extend quantitative validation to multi-scene and multi-sensor benchmarks as additional labeled real LWIR datasets become available, bridge discrete-library and continuous-emissivity modeling to accommodate intra-material variation, and explore joint variational refinement of $(T,V)$ coupled with automatic endmember estimation.

\IEEEtriggeratref{16}

\end{document}